\pdfoutput=1
\documentclass[letterpaper, 10 pt, conference]{ieeeconf}
\IEEEoverridecommandlockouts
\usepackage{amsmath}
\usepackage{graphicx}
\usepackage{booktabs}
\usepackage{cite}
\usepackage[hyphens]{url}
\usepackage{eso-pic}

\newcommand{\pizero}{$\pi_{0.5}$}

\title{\LARGE \bf
Task-Level Compute Energy of Asynchronous VLA Execution:\\
A Preregistered Real-Robot Study}

\author{Ruiyang Zhang, Tinghua Zhang, and Wu Yuan$^{*}$%
\thanks{The authors are with the Department of Biomedical Engineering,
The Chinese University of Hong Kong, Hong Kong SAR, China.
$^{*}$Corresponding author: Wu Yuan (\texttt{wyuan@cuhk.edu.hk}).}%
}

\begin{document}

\maketitle
\thispagestyle{empty}
\pagestyle{empty}

\begin{abstract}\boldmath
Asynchronous execution lets a vision-language-action (VLA) policy compute its
next action chunk while the robot keeps moving, removing the waits of blocking
execution. Whether this lowers compute energy on a real robot, with failed
attempts counted, is an open question. We compare blocking with fixed-grid
asynchronous execution of a fine-tuned \pizero{} policy on a Jetson Thor
driving an SO101 arm in a pick-and-place task at a 50\,ms action period,
measuring compute-platform input energy over whole attempts. In a
preregistered study with automatic completion detection and 246 paired
blocks, the Hodges--Lehmann paired difference was \textminus144\,J per
attempt (95\% interval \textminus174 to \textminus112), and mean energy was
20\% lower where both attempts completed on the first pass. The total-energy
ratio was 0.92 (0.82 to 1.04, including one). Timeouts made up 17\% of
attempts under each contract but accounted for about half the energy. A
descriptive model attributes most of the first-pass saving to the removed
wait and the higher cost of asynchronous timeouts to additional requests. At
the measured costs, mean energy breaks even if asynchronous execution times
out 3.9 percentage points more often.
\end{abstract}

\section{Introduction}
\label{sec:intro}

Vision-language-action (VLA)
policies map camera images, the robot state and a language instruction to
a chunk of future actions \cite{pi0,pi05}. On an embedded GPU platform, one
inference of such a policy takes several hundred milliseconds, which is
several control periods. How the controller bridges this time is a
deployment choice that we call the \emph{execution contract}. Under
\emph{blocking} execution the robot executes part of a chunk and then waits
for the next chunk. Under \emph{asynchronous} execution the next chunk is
computed while the current one is still being executed, and the robot does
not pause \cite{smolvla,rtc}.

Asynchronous execution has been developed for responsiveness, smooth motion
and shorter task time \cite{smolvla,rtc,vlash}. It can also reduce compute energy: a shorter attempt reduces the time for which the platform draws tens of watts between inferences. The two
contracts, however, do not execute the same actions. Asynchronous execution acts on older observations, which may change how often the task fails \cite{bid}, and issues inference requests at a higher rate, and every request costs energy. Delay compensation improved the success rate of asynchronous execution on a
physical robot~\cite{jetsonpi}. A failed attempt that runs to its time
limit costs several times as much as a successful one. Whether asynchronous
execution saves compute energy at the task level is therefore an empirical
question, and answering it requires a physical robot and a measure that
counts failed attempts.

Existing measurements do not answer this question. System studies of VLA
inference report latency, memory and energy per inference call or over
simulated episodes \cite{vishwanathan,zhou,jung}. Zhou \emph{et
al.}~\cite{zhou} also measure the power of the inference hardware and of the
arm during task execution on a physical robot, across hardware platforms. Li
\emph{et al.}~\cite{li} show that per-call metrics do not determine the cost
of executing a task. ActTune~\cite{acttune} counts failed episodes in its
energy per successful task, in simulation. Jung \emph{et al.}~\cite{jung}
characterize VLA workloads, including \pizero{} on a Jetson Thor, and evaluate
inference that overlaps with execution. Their closed-loop evaluation runs in
the LIBERO simulator, measures the GPU and CPU rails, averages energy over
successful episodes, and derives the control period from the inference time
and the overlap fraction. On physical arms, SkipVLA~\cite{skipvla} reports the per-trial energy of a Jetson Thor for a hybrid of planner and VLA, over successful trials only. VLA-ULAP~\cite{ulap} derives the energy per successful episode from per-call costs, without the time between calls. A
comparison of
execution contracts on a physical robot that counts failed attempts, at a
fixed control period and at the input of the compute platform, has not been
reported.

We compare blocking and fixed-grid asynchronous execution of a fine-tuned
\pizero{} policy~\cite{pi05} on an NVIDIA Jetson Thor~\cite{thor} that drives
an SO101 arm~\cite{so101} in a pick-and-place task. The contributions are as
follows.
\begin{enumerate}

\item \emph{Evaluation.} A preregistered~\cite{nosek}, paired comparison on a
physical robot that counts every analyzed attempt, failed or not, at the
input of the compute platform and at a fixed action period. A load cell under
the target bowl detects completion automatically. After two studies in which an operator's key press marked completion (Section~\ref{sec:earlier}), a confirmatory study
(Study~3, 264 planned paired blocks) compares the contracts, and an
estimation study (Study~4) crosses them with the number of flow steps.

\item \emph{Finding.} The typical paired difference favored asynchronous
execution by 144\,J, with 20\% lower mean energy in blocks where both
attempts completed on the first pass, but a saving in mean energy over all attempts was not established. Timeouts made up about 17\% of attempts under each contract but accounted for about half of all energy, and an asynchronous timeout cost more than a blocking one.

\item \emph{Implication for deployment.} At the measured costs, break-even
occurs when the asynchronous timeout rate exceeds the blocking rate by
3.9 percentage points for mean energy or 2.7 points for energy per completed
task. A post hoc descriptive two-term model, which also predicts the mean energy of
the 88 attempts of Study~4 at the same setting within 0.1\%, assigns most
of the first-pass saving to the removed wait and the extra cost of a timeout
to its additional requests.

\end{enumerate}
The registration, protocol, code, data and deviation log are
archived, and the anonymized copy prepared for review is available.%
\footnote{\url{https://figshare.com/s/9c40d5100a6965919c2d}. The original
registration is on OSF (\url{https://osf.io/jcv8z/}), under embargo until
27~November 2030.}

\section{Execution Contracts and Energy Boundary}
\label{sec:contracts}

\subsection{Policy and Control Loop}

All studies use one \pizero{} checkpoint, fine-tuned for 2,000 updates on 45
teleoperated demonstrations of the task, 11 of which include a new grasp after
a failed grasp or a drop. Inference runs in PyTorch on the GPU without
compilation, with bfloat16 parameters in the language and action transformers
and float32 vision and normalization components. Both cameras are configured
at 640$\times$480 pixels and 30 frames per second, and each image is resized
with padding to 224$\times$224.
The policy takes the front and wrist camera images, the measured joint positions and the instruction as input and predicts a chunk of $H=50$ actions. Each action is a
set of six absolute joint targets, five for the arm and one for the gripper. A
chunk is generated by integrating a flow-matching model~\cite{flowmatching}
from Gaussian noise in $n$ equal steps, where $n$ is the number of function evaluations (NFE), 6 unless stated otherwise. The controller sends one
action every $P=50$\,ms, the rate of the teleoperated demonstrations, and uses $k=30$ actions of each chunk. Before a target
is sent, a guard that is the same under both contracts clips it to the
calibrated joint range, limits the change of each arm joint target to
1.2$^\circ$ per step (24$^\circ$/s), and bounds how far a
closing gripper target may lead the measured position. A joint that lags its
target by more than 20$^\circ$ stops the attempt.
In Study~3 an inference request took a median of 0.38\,s and at most 0.42\,s
from submission to result, about eight control periods.

\subsection{The Two Contracts}

\emph{Blocking.} The controller sends rows 0 to 29 of a chunk, captures an
observation after the last of them, submits an inference request and waits for
the result. During the wait no new action row is consumed: the arm joints
keep their last targets, and the gripper may continue to track its last
requested target.

\emph{Asynchronous, fixed grid.} Chunks are adopted on a fixed grid of 30
steps. The request for chunk $q\ge 1$ is submitted $d=10$ steps (0.5\,s)
before step $30q$, with the observation captured at that moment, and the robot
continues with the current chunk. At step $30q$ the controller adopts the new
chunk and executes its rows 10 to 39, because rows 0 to 9 describe steps that
have already passed. Only the first chunk, which is requested at step 0 and
executed from row 0, is preceded by a wait. A result that is not ready at its
adoption step would end the attempt as an abort, which did not occur in any
analyzed attempt. At adoption, the observation from which an asynchronous chunk was computed is already ten steps old. The chunk is executed up to row 39 instead of row 29 and is not conditioned on the actions already committed, unlike real-time chunking~\cite{rtc}. The comparison is therefore between two complete
execution contracts, not an isolated effect of overlapping inference.

\begin{figure}[t]
  \centering
  \includegraphics[width=\columnwidth]{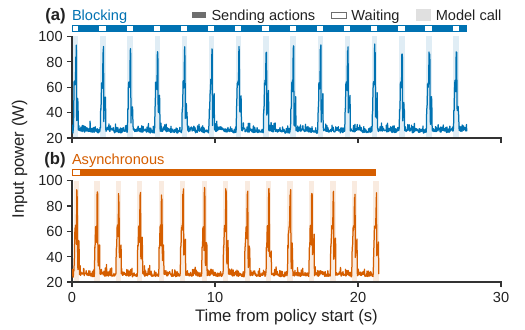}
  \caption{Input power of the compute platform during one paired block
  (Study~3, session~4, block~7; both attempts completed on the first pass):
  (a) blocking, (b) asynchronous execution. Shaded spans are model calls. The
  strip above each trace shows when the controller was sending actions
  (filled) and when it was waiting for a chunk (blank). Blocking execution
  waits at every request; asynchronous execution waits only for its first
  chunk.}
  \label{fig:traces}
\end{figure}

Fig.~\ref{fig:traces} shows the input power during one paired block. Power
is about 27\,W outside model calls and, during a model call, rises to peaks above 90\,W and averages about 56\,W. Under blocking execution each model call
falls in a wait, whereas under asynchronous execution it overlaps with the execution
of the current chunk.

\subsection{Energy Boundary}

Energy is measured at the input of the compute platform. The Jetson AGX Thor
developer kit has an INA238 monitor on its carrier board that reports the
input power (VIN) of the whole kit, module and carrier
board~\cite{thorpower}. A separate process polled it every 20\,ms. Each reading was time-stamped at the midpoint of the read, and power was integrated with
the trapezoid rule. Read back after the studies under the same system
software, the monitor averaged 16 conversions of 84\,$\mu$s on each of three channels, so each reading covers a conversion cycle of about 4\,ms in every 20\,ms.
After the studies, an uncalibrated USB-C meter (Juwei J7-c) in the supply
line indicated 0.1 to 1.1\% less energy than the monitor (0.03 to 0.66\,W
in mean power) over six 10-min windows at steady loads of about 26, 43 and
62\,W, with no policy running.
The integral runs from the start of the policy to the end of the drain, that
is, until any inference still outstanding at the stop has finished and the
queued task records have been written. An attempt that has not ended 120\,s
after its start is stopped and counted as a timeout. Every analyzed attempt
contributes its full energy, whatever its outcome. The two cameras and the
load-cell interface (about 0.45\,W by specification) are powered from the
kit's USB ports and are inside this boundary. The servos of the arm have a
separate supply and were not measured. No idle power is subtracted. We call
this quantity compute-platform energy.

\section{Experimental Design}
\label{sec:design}

\subsection{Platform and Task}

\begin{figure}[t]
  \centering
  \includegraphics[width=0.9\columnwidth]{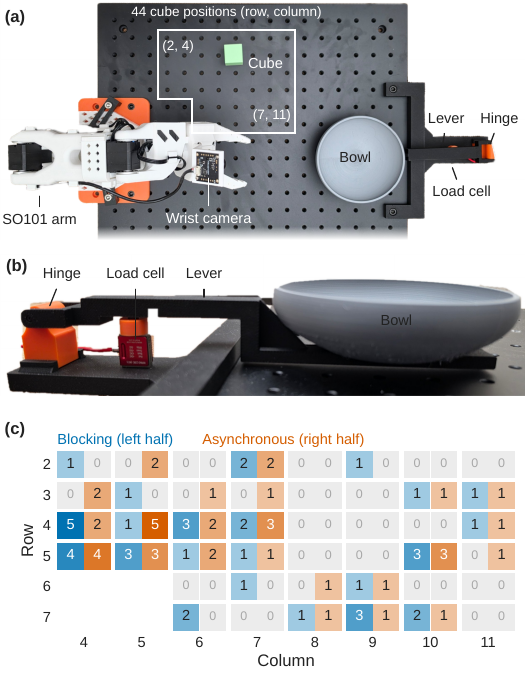}
  \caption{Workspace and completion detector. (a) Top view; the outline marks
  the 44 cube positions, indexed by row and column of the perforated board
  (hole pitch 25\,mm).
  (b) Side view of the completion detector: the bowl rests on a hinged lever that presses
  on a load cell. Photograph backgrounds were removed, and the top view was
  rectified to the board plane. (c) Timeouts per cube
  position in the primary analysis of Study~3, under blocking (left half) and
  asynchronous execution (right half), out of five or six attempts per
  contract. The four positions next to the arm base were excluded before the
  studies.}
  \label{fig:holes}
\end{figure}

The robot is an SO101 arm~\cite{so101} with six position-controlled servos.
The robot interface and the policy implementation are based on
LeRobot~\cite{lerobot}, and the safety guards, the data and training adapters,
and the execution logic of the two contracts were written for this project.
The computer is an NVIDIA Jetson AGX Thor developer kit~\cite{thor} in its
default 120\,W power mode, with clock frequencies capped by that mode and
not locked. The task is to pick up a 6\,g cube with 25\,mm sides and place
it in a bowl of 125\,mm diameter (Fig.~\ref{fig:holes}).
The cube starts in a fixed orientation at one of 44 holes of a perforated board, grouped into four spatial strata of 11. Four holes next to the
arm base had been excluded before the first study, after pilot failures there.
An operator places the cube and starts the attempt. The two attempts of a
block use the same hole and the same sequence of initial noise for the flow
model.

\subsection{Automatic Completion Detection}

The bowl is fixed to a hinged lever that rests on a load cell (FUTEK LSB201,
5\,lb capacity; Fig.~\ref{fig:holes}(b)), and a detector process on a reserved
CPU core reads the load about 100 times per second. The attempt ends when the
load, taken relative to its mean over the 2\,s before the start and smoothed
over 0.2\,s, has stayed between 4.5 and 15\,g for 0.5\,s with a range of at
most 1.5\,g. The lever amplifies a load at the center of the bowl about 3.8-fold at the sensor (moment arms of 190\,mm and 50\,mm). The sensor interface reports uncalibrated gram-equivalent readings, and the 6\,g cube reads about 11\,g. The rule
was developed in 100 pilot attempts that enter no analysis, and it was
frozen before registration.

After collection and before any analysis by contract, one author audited the
detector against phone video of the sessions. None of the 108 timeouts of the
primary analyses showed a cube resting in the bowl undetected. The audit covered 51 of the 408 detector stops in Study~3 and 23 of the 149 in Study~4: every stop that met fixed signal criteria and a random sample of the others. The cube was in the bowl in every audited stop. For 20 audited items the match between video and attempt
rests on that author's confirmation.

\subsection{Registration, Analysis and Sample Size}

The hypothesis, design, detection rule, retention rules and analysis of both
studies were registered on OSF before the first formal attempt, with the code,
the schedules and a detailed protocol bound to the registration by hash.

Study~3 has one confirmatory hypothesis: the Hodges--Lehmann (HL)
estimate~\cite{hl} of the paired energy difference, asynchronous minus
blocking, is below zero. With $D_i$ the difference in block $i$, the estimate
is the median of all averages $(D_i+D_j)/2$ with $i\le j$, the pseudomedian of
the differences. We call it the typical paired difference and estimate the
mean paired difference separately. The hypothesis is supported if the upper
end of the 95\% interval is below zero.
The interval is a percentile bootstrap over the 44 holes with 10{,}000 resamples. Each resample draws holes with replacement and includes all blocks of each drawn hole. The registered secondary quantities, with intervals
from the same resamples and no decision rule, are the total-energy ratio,
the mean paired difference, the timeout-rate difference, a three-term
decomposition of the mean difference with its break-even timeout-rate
difference (Section~\ref{sec:costaccount}), and the energy per autonomous
completion (the total energy of all attempts divided by the number of autonomous completions). The sensitivity analyses in the upper part of
Table~\ref{tab:sens} were also registered, and analyses added after the registered analysis are marked post hoc.

Study~3 was planned as 264 paired blocks, 44 holes in six rounds, in 12
sessions of 22 blocks, each balanced over the strata and over which contract
runs first. The sample size was set by collection capacity, and the registration states that the mean might remain unresolved.
Study~4 has 44 blocks of four attempts, both contracts at NFE~3
and NFE~6, one block per hole in four sessions, with the order within a block
from a Williams design~\cite{williams}, and no hypothesis. Every session
starts with a warm-up attempt that is not analyzed. The operator's schedule
named the hole and not the contract. The contract can be recognized from the
motion once an attempt runs, but completed attempts are ended by the detector,
not by the operator. Outcome labels and the detector audit
were frozen before any analysis by contract, and the registered analysis was
then run once.

\subsection{Sample Flow and Deviations}
\label{sec:flow}

Sessions~1 to~11 of Study~3 ran as planned, with 484 formal attempts. The raw
records of the first run of session~12, with 36 formal attempts, were overwritten, and the session was repeated in full (44 formal attempts). The registered
rules allow an attempt to be replaced only by an eligible equipment re-run,
which the repeat was not, and do not fill a missing cell. Before any analysis
by contract we therefore fixed the primary analysis as the 246 of 264 blocks
whose first execution is on record (492 attempts) and excluded the 18 blocks
of the lost run. Table~\ref{tab:sens} also gives the estimates with the
repeated attempts used instead (264 blocks) and with session~12 left out
(242 blocks). All 176 attempts of Study~4 are analyzed.

Three attempts of the primary analyses were ended by the operator: two with the safety stop (one blocking attempt in Study~3 and one asynchronous attempt at NFE~6 in Study~4) and one by a mistaken key press (an asynchronous attempt at NFE~3 in Study~4). Their energy is included, and they are counted as ``other'' rather than as completions. The
deviation log in the archived materials lists these and all other deviations.

\subsection{Outcome Labels}
\label{sec:labels}

Whether an attempt completed on the first pass or after a recovery (a new grasp after a failed grasp or a drop) is used only in the
descriptive analyses of Section~\ref{sec:account}. Following the registered
procedure, a vision-language model (GPT-6.2 Sol, OpenAI) labeled anonymized
onboard frames, blind to contract, energy and order. One author then
reviewed, from frames and video clips with the attempt number masked, every
recovery label,
every completed attempt on which the model could not decide between the two
(148 of the 540 recorded attempts of Study~3, which are 528 formal attempts
and 12 warm-ups), every conflict with the stop event, and a random sample
of first-pass labels. The review changed none of the model's 26 recovery
labels and none of 40 sampled first-pass labels (exact 95\% lower bound of
the latter agreement, 91\%).

\subsection{Operator-Ended Studies}
\label{sec:earlier}

Studies~1 and~2 used the same system and locally frozen protocols, with an
operator's key press marking completion. In Study~1 the point estimate of mean
energy per attempt was 11 to 26\% lower under asynchronous execution in four
settings of NFE and $k$, with every 95\% interval including zero. Study~2
used the settings of Study~3 in 80 paired blocks: the HL difference was
$-102.7$\,J ($-150.2$ to $-47.9$), the total-energy ratio 1.060 (0.846 to
1.311), and 6 blocking and 10 asynchronous attempts timed out. Studies~1
and~2 do not enter the primary analysis of Study~3.

\section{Confirmatory Study (Study 3)}
\label{sec:study3}

\subsection{Sample, Outcomes and Timing}

The primary analysis uses 246 of the 264 planned blocks (492 attempts;
Section~\ref{sec:flow}).
Each contract produced 204 autonomous completions (Table~\ref{tab:s3}).
Blocking execution had 41 timeouts and one safety stop, and asynchronous execution had 42 timeouts. Both attempts of a block timed out in 17 blocks, only the
blocking attempt in 24, and only the asynchronous attempt in 25. Timeouts were
concentrated at the same holes under both contracts (Fig.~\ref{fig:holes}): 16
of the 44 holes had none, and eight adjacent holes close to the arm base
(rows~4 and~5, columns~4 to~7) held 42 of the 83. In the timeouts at these
holes the arm was observed to keep retrying the grasp until the time limit.
In a post hoc split by position, the timeout rates under blocking and asynchronous execution were 44\% and 49\% at these eight holes (45 blocks), against 10.4\% and 10.0\% at the other 36 (201 blocks). With holes resampled within each group, the total-energy ratio was 1.045 (0.825 to 1.351) and 0.872 (0.763 to
0.989). The eight holes were identified from the outcomes, so this split is
descriptive.

Actions were sent on a 50\,ms grid. The interval between consecutive software
send times, extracted post hoc, had a median within 0.4\,ms of 50\,ms under
both contracts.
Under asynchronous execution its 99th percentile was 67 to 68\,ms and its
maximum 77\,ms (196{,}142 intervals). Asynchronous execution never entered
the wait state after its first chunk in any of its 246 attempts, and every
later inference result was ready at least 79\,ms before its adoption step
(median 114\,ms).

\begin{table}[t]
  \caption{Study 3: outcomes and registered estimates (246 paired blocks).
  Estimates are asynchronous relative to blocking, with 95\% intervals.}
  \label{tab:s3}
  \centering
  \footnotesize
  \begin{tabular}{@{}lrr@{}}
    \toprule
    Per contract & Blocking & Asynchronous \\
    \midrule
    Attempts & 246 & 246 \\
    Autonomous completions & 204 & 204 \\
    \quad on the first pass & 193 & 191 \\
    \quad after a recovery & 11 & 13 \\
    Timeouts & 41 & 42 \\
    Other (safety stop) & 1 & 0 \\
    Mean energy per attempt (J) & 1518.3 & 1401.4 \\
    Median duration (s) & 31.2 & 23.4 \\
    Energy per completion (J) & 1830.9 & 1689.9 \\
    Share of energy in timeouts & 43\% & 51\% \\
    \midrule
    Estimate & Value & 95\% interval \\
    \midrule
    \textbf{HL paired difference (J)} & $\mathbf{-144.3}$ & $\mathbf{-174.4}$ to $\mathbf{-112.5}$ \\
    Total-energy ratio & 0.923 & 0.815 to 1.039 \\
    Mean paired difference (J) & $-116.9$ & $-292.1$ to $58.5$ \\
    Timeout-rate difference (pp) & $0.4$ & $-5.3$ to $6.4$ \\
    Energy per completion, ratio & 0.923 & 0.765 to 1.116 \\
    \addlinespace
    Cost decomposition~\eqref{eq:account} (J): & & \\
    \quad non-timeout cost & $-166.9$ & $-235.6$ to $-105.7$ \\
    \quad timeout rate & $13.5$ & $-174.4$ to $213.9$ \\
    \quad timeout cost & $36.5$ & $22.6$ to $52.0$ \\
    Break-even difference (pp): & & \\
    \quad own timeout costs & 3.9 & 1.9 to 6.1 \\
    \quad pooled timeout cost & 5.2 & 3.3 to 7.3 \\
    \quad per completion$^{\dagger}$ & 2.7 & 1.3 to 4.2 \\
    \bottomrule
    \multicolumn{3}{@{}l}{$^{\dagger}$Post hoc.}
  \end{tabular}
\end{table}

\subsection{Primary Result}

\begin{figure}[t]
  \centering
  \includegraphics[width=\columnwidth]{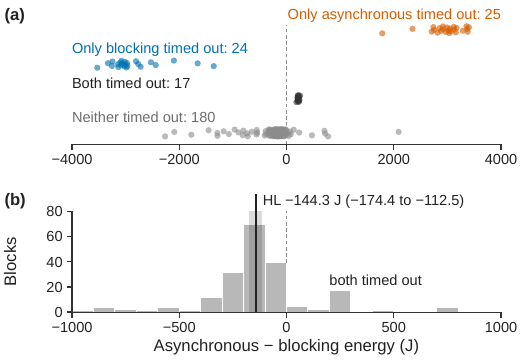}
  \caption{Paired energy differences, asynchronous minus blocking, for the 246
  blocks of Study~3. (a) All differences, grouped by which attempt of the
  block timed out. (b) The range within $\pm$1\,kJ; the vertical line and
  band mark the HL estimate and its 95\% interval.}
  \label{fig:pairs}
\end{figure}

The registered hypothesis is supported. The HL paired difference,
asynchronous minus blocking, is $-144.3$\,J per attempt (95\% interval
$-174.4$ to $-112.5$), and 193 of the 246 paired differences are negative
(Fig.~\ref{fig:pairs}). The median paired difference (post hoc) is $-150.5$\,J.
The per-session HL estimate is negative in every session: between $-79.0$ and
$-195.5$\,J in sessions~1 to~11, and $-2.6$\,J in session~12, which retains
four blocks.

\subsection{Total and Mean Energy}

Over all attempts, the total-energy ratio was 0.923 (95\% interval
0.815 to 1.039), with the interval including one. The mean paired difference
is $-116.9$\,J ($-292.1$ to $58.5$). Energy per autonomous completion has
the same ratio, because both contracts completed 204 attempts, with a wider
interval (0.765 to 1.116). The timeout-rate difference is 0.4 percentage
points ($-5.3$ to $6.4$). The registered exploratory estimate that pools
Studies~2 and~3 (326 blocks, no interval specified) is a total-energy ratio
of 0.950 and a timeout-rate difference of 1.5 points.

Fig.~\ref{fig:pairs} shows why the two summaries differ. Most paired
differences lie in a narrow cluster below zero, which the HL estimate
describes. The 49 blocks in which exactly one attempt timed out lie near
$\pm$3\,kJ, about twenty times the typical difference, and they set the width
of the interval of the mean. Timeouts account for 43\% of all blocking energy and 51\% of all asynchronous energy.

\subsection{Cost Decomposition and Break-Even}
\label{sec:costaccount}

The registered cost decomposition splits the mean difference. With $p$ the
timeout rate, $m$ the mean energy of attempts that did not time out and $t$
the mean energy of a timeout, for asynchronous ($A$) and blocking ($B$)
execution,
\begin{equation}
\begin{aligned}
\bar{E}_A-\bar{E}_B ={}& (1-p_B)(m_A-m_B) + (p_A-p_B)(t_A-m_A)\\
                       & + p_B\,(t_A-t_B).
\end{aligned}
\label{eq:account}
\end{equation}
The three terms are $-166.9$\,J for the cost of attempts that did not time
out, $13.5$\,J for the timeout rate and $36.5$\,J for the cost of a timeout
(Table~\ref{tab:s3}). Attempts that did not time out cost 1034.8\,J under
blocking and 834.5\,J under asynchronous execution, and a timeout cost 3935.9\,J
and 4154.8\,J. The decomposition is an accounting identity: it conditions on
the outcome, which the contract may itself influence.

\begin{figure}[t]
  \centering
  \includegraphics[width=\columnwidth]{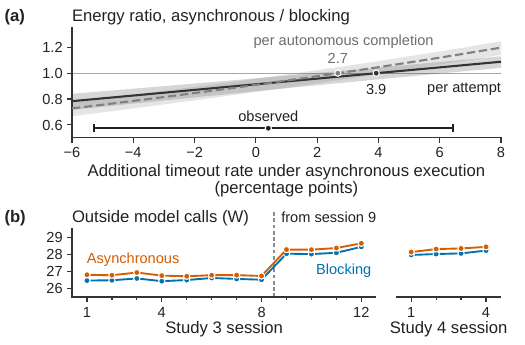}
  \caption{(a) Energy ratio, asynchronous over blocking, as a function of the
  additional timeout rate under asynchronous execution, with the measured
  costs held fixed (post hoc): per attempt and per autonomous completion,
  with pointwise 95\% intervals. The ratios reach one at 3.9 and 2.7
  percentage points. The bar shows the observed timeout-rate difference and
  its 95\% interval. (b) Time-weighted mean input power outside model calls,
  per session and contract; the dashed line marks the step before session~9.
  Study~3 uses the 492 attempts of the primary analysis (session~12: 8
  attempts); Study~4 uses its 88 attempts at NFE~6.}
  \label{fig:step}
\end{figure}

Holding the measured costs and blocking timeout rate fixed, mean-energy
break-even occurs when the asynchronous timeout rate exceeds the blocking
rate by 3.9 percentage points (1.9 to 6.1). With one pooled timeout cost
for both contracts the figure is 5.2 (3.3 to 7.3). Both forms were
registered. For the energy per autonomous completion the corresponding
figure (post hoc) is 2.7 points (1.3 to 4.2), because a timeout also removes
a completion (Fig.~\ref{fig:step}(a)). The interval of the observed
difference includes all three break-even values.

\subsection{Sensitivity Analyses}

Table~\ref{tab:sens} lists the registered sensitivity analyses and three post
hoc ones. The HL estimate stays between $-141.9$ and $-149.3$\,J, with every interval excluding zero. Leaving out one session or one spatial stratum at a
time, or splitting by which contract ran first, gives $-134.5$ to
$-152.2$\,J.

The interval of the total-energy ratio excludes one when the 12 sessions
are resampled, although a bootstrap over so few units tends to give intervals
that are too narrow, and when the energy counted for a timeout is cut at
60\,s or 90\,s. The latter rows keep the outcomes observed under the 120\,s limit. A post hoc variant that also reclassifies every attempt running past 60\,s or 90\,s as a timeout gives similar ratios of 0.887 (0.836 to 0.939) and 0.903 (0.818 to
0.991).

\begin{table}[t]
  \caption{Study 3: sensitivity analyses. HL in J per attempt; total-energy
  ratio is asynchronous over blocking.}
  \label{tab:sens}
  \centering
  \footnotesize
  \setlength{\tabcolsep}{1.6pt}
  \begin{tabular}{@{}lll@{}}
    \toprule
    Analysis & HL (95\% interval) & Ratio (95\% interval) \\
    \midrule
    Primary, 44 holes & $-144.3$ ($-174.4$, $-112.5$) & 0.923 (0.815, 1.039) \\
    Resampling blocks & $-144.3$ ($-171.5$, $-115.6$) & 0.923 (0.821, 1.039) \\
    Resampling sessions & $-144.3$ ($-163.2$, $-124.0$) & 0.923 (0.867, 0.999) \\
    Stop at load onset & $-143.9$ ($-174.2$, $-111.6$) & 0.923 (0.810, 1.044) \\
    No detector exceptions & $-149.2$ ($-178.5$, $-119.7$) & 0.891 (0.781, 1.019) \\
    Timeouts cut at 60\,s & $-143.0$ ($-172.6$, $-112.8$) & 0.878 (0.816, 0.938) \\
    Timeouts cut at 90\,s & $-144.3$ ($-175.0$, $-113.7$) & 0.903 (0.817, 0.991) \\
    \midrule
    \multicolumn{3}{@{}l}{\emph{Post hoc}} \\
    S12 repeats used$^{a}$ & $-149.3$ ($-179.8$, $-120.4$) & 0.902 (0.796, 1.018) \\
    S12 excluded$^{b}$ & $-145.2$ ($-176.1$, $-113.0$) & 0.921 (0.810, 1.041) \\
    Session power offset out & $-141.9$ ($-171.2$, $-110.4$) & 0.923 (0.815, 1.040) \\
    \bottomrule
    \multicolumn{3}{@{}l}{$^{a}$Session 12, 264 blocks. $^{b}$242 blocks.}
  \end{tabular}
\end{table}

\section{Energy Model and Platform Power}
\label{sec:account}

Table~\ref{tab:account}(a) is registered. The post hoc analyses that follow use a descriptive model to explain why asynchronous execution lowers the energy of a typical attempt but raises the cost of a timeout.

\subsection{First-Pass Attempts}

In 163 blocks both attempts completed on the first pass
(Table~\ref{tab:account}). There the asynchronous attempt used on average 191.2\,J less energy (less in 158 of the 163 blocks) and took 7.00\,s less time (less in 161). Of
the 7.00\,s, 6.25\,s is time in the controller's wait state: 6.74\,s per attempt under blocking execution (0.43\,s per request), against 0.49\,s per attempt under asynchronous execution. The number
of inference requests is similar, 15.6 and 14.9, and the time-weighted input
power is higher under asynchronous execution, 34.6 against 32.8\,W, because
similar requests fall in less time.

\begin{table}[t]
  \caption{Energy model. (a) Means over the 163 blocks (326 attempts) in which
  both attempts completed on the first pass. (b) The two-term model, fitted on
  those 326 attempts, checked on the other 166 attempts; residuals are
  measured minus predicted.}
  \label{tab:account}
  \centering
  \footnotesize
  \begin{tabular}{@{}lrrr@{}}
    \toprule
    (a) Paired first-pass blocks & Blocking & Async. & Difference \\
    \midrule
    Energy (J) & 945.0 & 753.8 & $-191.2$ \\
    Duration (s) & 28.8 & 21.8 & $-7.00$ \\
    \quad of which wait (s) & 6.74 & 0.49 & $-6.25$ \\
    Inference requests & 15.58 & 14.91 & $-0.67$ \\
    Time-weighted power (W) & 32.81 & 34.58 & $1.77$ \\
    \midrule
    (b) Held-out attempts & $n$ & Mean (J) & Residual (J) \\
    \midrule
    Blocking, first-pass & 30 & 1080 & $3.1$ \\
    Blocking, recovery & 11 & 2265 & $5.1$ \\
    Blocking, timeout & 41 & 3936 & $4.9$ \\
    Asynchronous, first-pass & 28 & 913 & $0.3$ \\
    Asynchronous, recovery & 13 & 1678 & $6.9$ \\
    Asynchronous, timeout & 42 & 4155 & $13.1$ \\
    \bottomrule
    \multicolumn{4}{@{}l}{Also held out: one blocking safety stop (775\,J, residual 13.9\,J).}
  \end{tabular}
\end{table}

\subsection{Two-Term Model}

We describe the energy of attempt $i$ in session $s$ by
\begin{equation}
E_i \approx a_s\,T_i + b\,N_i ,
\label{eq:twoterm}
\end{equation}
with $T_i$ the duration and $N_i$ the number of inference requests. The
duration coefficient takes one value for sessions~1 to~8 and one for
sessions~9 to~12, for the reason given in Section~\ref{sec:step}. A
least-squares fit without intercept on the 326 first-pass attempts of
Table~\ref{tab:account}(a) gives $a=25.75$\,W and 27.29\,W and $b=12.29$\,J
per request, with an RMS residual of 8.1\,J.

The descriptive model uses the duration $T_i$ and request count $N_i$
observed after each attempt. The duration coefficient is the power assigned
to elapsed time, including the time inside model calls, and the request
coefficient is the additional energy per request. Within one contract,
duration and request count are nearly proportional, so the two coefficients
are separated mainly by the contrast between contracts.

On the 166 held-out attempts the mean residual is 6.1\,J and the RMS residual
26.3\,J. By outcome class, the mean residual is at most 0.5\% of the mean
energy, including for recoveries and timeouts, which did not enter the fit
(Table~\ref{tab:account}(b)). Fitting without one session at a time and
predicting all attempts of that session gives an RMS residual of 16.6\,J. The session totals are within 0.5\%, and within 1.3\% for the eight attempts of
session~12. With a single duration coefficient the RMS residual on the
held-out attempts rises to 70.4\,J.

Under the model, the first-pass saving splits into 183.2\,J from the shorter
duration, of which 163.6\,J (86\% of the measured saving) corresponds to the
removed wait, and 8.2\,J from 0.67 fewer requests. Their sum, 191.4\,J, is
close to the measured 191.2\,J.

Timeouts show the contribution of additional requests. A timeout lasts
120\,s under both contracts but contains 80.7 requests under asynchronous
execution against 63.6 under blocking.
Under the model, the request term accounts for 210\,J of the 219\,J by which an asynchronous
timeout costs more, a difference that enters the third term
of~\eqref{eq:account}.
Over all 492 attempts asynchronous execution ran for 12.4\% less time and
issued 10.7\% more requests. The duration term is $-37.1$\,kJ and the request
term $8.0$\,kJ, against a measured difference of $-28.8$\,kJ. The additional
requests arise in timeouts. Attempts that did not time out issued fewer
requests under asynchronous execution.

\subsection{Power During and Outside Model Calls}

Splitting each power trace at the start and end of every model call gives a
mean power of 27.0\,W (blocking) and 27.2\,W (asynchronous) outside model
calls, and of 56.1 and 56.7\,W during them. A model call lasts 0.37\,s
(Fig.~\ref{fig:traces}).
The duration coefficients are about 0.9\,W below the power outside model
calls, consistent with request-related energy that falls outside the
model-call window and that the regression assigns to the request term.

\subsection{A Step in Platform Power}
\label{sec:step}

From session~9 of Study~3 onward, and in all four sessions of Study~4, the
platform drew about 1.5\,W more in both states (Fig.~\ref{fig:step}(b) shows
the power outside model calls). The session means outside model calls are
26.6 to 26.7\,W in sessions~1 to~8 and 28.1 to 28.5\,W in sessions~9 to~12. During model calls they are 55.9 to 56.1\,W and 57.5 to 58.3\,W, while the
median duration of a model call changed by less than 1\,ms. Between
sessions~8 and~9, which were 20\,h apart, the system logs show no reboot,
suspend or change of USB devices, display or power mode; the only recorded
change is a remote-desktop application opened six minutes before session~9.
The cause of the step is unknown.

A power offset common to both attempts of a block does not cancel in their
energy difference when the attempts differ in duration. We therefore removed
the session offset, $E_i^{*}=E_i-(c_s-c_{\mathrm{ref}})\,T_i$, with $c_s$ the
session's power outside model calls and $c_{\mathrm{ref}}=26.64$\,W its value
in sessions~1 to~8. The HL difference becomes $-141.9$\,J ($-171.2$ to
$-110.4$) and the total-energy ratio 0.923 (0.815 to 1.040). Within a session
this power also rose by 0.8 to 1.0\,W. Removing a linear trend per session as
well gives $-142.0$\,J ($-171.7$ to $-110.6$).
Estimated separately, the HL difference is $-144.9$\,J in sessions~1 to~8 and
$-141.8$\,J in sessions~9 to~12. The paired effect is therefore similar
before and after the step.

\section{Estimation Study on the Number of Flow Steps (Study 4)}
\label{sec:study4}

Study~4 crossed the contract with NFE~3 and NFE~6 in 44 blocks of four
attempts and was registered as an estimation study without a decision rule
(Table~\ref{tab:s4}). The HL contract-effect estimates are negative at both
levels ($-95.3$\,J at NFE~3 and $-113.8$\,J at NFE~6), with 95\% intervals
including zero at this sample size, and the interaction is unresolved
($-11.4$\,J). Under blocking execution, the HL difference of NFE~6 over NFE~3
is 47.9\,J (15.6 to 96.6), yet the mean energies are nearly equal, with one
timeout fewer at NFE~6 (5 against 6). Total-energy
ratios remain near one with wide intervals, reflecting slightly more timeouts
and one operator stop at each NFE level under asynchronous execution.

\begin{table}[t]
  \caption{Study 4 (44 blocks, estimation only). Contrasts with 95\%
  intervals; total-energy ratios are asynchronous over blocking, or NFE~6
  over NFE~3; the interaction ratio is the ratio of the two contract ratios.}
  \label{tab:s4}
  \centering
  \footnotesize
  \setlength{\tabcolsep}{4pt}
  \begin{tabular*}{\columnwidth}{@{\extracolsep{\fill}}lrrrrr@{}}
    \toprule
    Condition & Compl. & Timeouts & Other & Median (s) & Mean (J) \\
    \midrule
    Blocking, NFE 3 & 38 & 6 & 0 & 25.3 & 1302.6 \\
    Blocking, NFE 6 & 39 & 5 & 0 & 25.9 & 1301.2 \\
    Async., NFE 3 & 36 & 7 & 1 & 21.1 & 1338.1 \\
    Async., NFE 6 & 36 & 7 & 1 & 20.9 & 1322.9 \\
  \end{tabular*}
  \vspace{2pt}
  \begin{tabular*}{\columnwidth}{@{\extracolsep{\fill}}lll@{}}
    \midrule
    Contrast & HL (J) & Total-energy ratio \\
    \midrule
    Contract at NFE 3 & $-95.3$ ($-152.5$, $2.2$) & 1.027 (0.743, 1.407) \\
    Contract at NFE 6 & $-113.8$ ($-167.3$, $9.0$) & 1.017 (0.715, 1.418) \\
    NFE 6 vs 3, blocking & $47.9$ ($15.6$, $96.6$) & 0.999 (0.741, 1.351) \\
    NFE 6 vs 3, async. & $34.6$ ($-14.6$, $73.8$) & 0.989 (0.702, 1.374) \\
    Interaction & $-11.4$ ($-86.3$, $84.6$) & 0.990 (0.605, 1.602) \\
    \bottomrule
  \end{tabular*}
\end{table}

Checked post hoc, the model of~\eqref{eq:twoterm} transfers to this study.
With the coefficients of sessions~9 to~12 of Study~3, the 88 attempts at
NFE~6 are predicted with a mean residual of 1.5\,J, 0.1\% of their mean
energy, and an RMS residual of 15.4\,J. The same coefficients overpredict
the attempts at NFE~3 by 2.2\%. Refitted within Study~4, the duration
coefficient is 27.4\,W and the request coefficient is 10.9\,J at NFE~3 and
12.1\,J at NFE~6 (RMS residual 17\,J), while the wait per request under
blocking execution is 0.38\,s and 0.43\,s: three more flow steps add about
1.2\,J and 49\,ms per request, much less than the wait removed by
asynchronous execution. Asynchronous execution never waited after its first
chunk, with minimum adoption margins of 132\,ms at NFE~3 and 76\,ms at NFE~6.

\section{Discussion and Conclusion}
\label{sec:discussion}

\emph{Typical and aggregate energy.} The descriptive model assigns most of
the first-pass saving to time: the platform draws about 27\,W even outside
model calls, blocking execution waits 0.43\,s per request, and asynchronous
execution removes that time, while the energy tied to inference requests
hardly changes. Under this model, the saving scales with the power drawn
outside model calls and with the wait per request. Faster or compiled inference would shorten the blocking wait and reduce both the per-attempt
saving and the break-even timeout margin.

The saving also depends on the energy boundary. Over active attempts, energy
and duration fell by 20\% and 24\% on paired first-pass blocks and by 7.7\%
and 12.4\% overall. If the platform instead stays powered until the next task
at a fixed arrival rate, the duration term in~\eqref{eq:twoterm} largely
drops out and the request term remains, adding about 33\,J per attempt under asynchronous execution. Jung \emph{et al.}~\cite{jung}, who measure the GPU
and CPU rails, likewise report energy rising with overlap. The arm servos lie
outside the measured boundary. On paired first-pass blocks, compute and arm
together would use more energy under asynchronous execution only if the mean
servo power under asynchronous execution exceeded 8.8\,W plus 1.32 times that
under blocking execution.

Mean energy depends on timeouts. A timeout cost 3.8 times as much as an attempt
that did not time out under blocking execution and 5.0 times as much under
asynchronous execution, and one attempt in six timed out. In Study~3 the
timeout rates were almost equal, but the interval of their difference
($-5.3$ to $6.4$ points) includes both break-even values, 3.9 points per
attempt and 2.7 points per completion. The timeout rate was 17\%, against 10\% in Study~2, and half of the timeouts occurred at eight neighboring positions, so the share of energy in timeouts and the mean result depend on where the cube is placed.

\emph{Implications.} First, energy comparisons of execution or inference
settings should count failed attempts and report the timeout rate and cost
next to the mean; a comparison on completed attempts alone would have
overstated the saving here. Second, the time limit is part of the result. The
limit of 120\,s is four to five times the median duration, and with timeouts
counted for 60\,s instead, the interval of the total-energy ratio excludes one
(Table~\ref{tab:sens}).

\emph{Scope.} The measurements cover the tested task, robot, compute platform,
checkpoint, uncompiled inference stack and chunk schedule ($k=30$, $d=10$),
using a fixed-grid asynchronous contract without conditioning on committed
actions. Because this contract already waits only for its first chunk,
contracts that condition
on committed actions or future states~\cite{rtc,vlash,jetsonpi} cannot remove further wait. Under~\eqref{eq:twoterm} their energy would differ through the cost per request and the timeout rate, which need to be measured under the same energy boundary and time limit. The input monitor was checked at steady loads up to 62\,W; its
response to peaks above 90\,W and to the pulsed load of a running policy was
not evaluated. A common multiplicative gain error would leave the energy
ratios unchanged, and an offset of 1\,W would change the first-pass
difference by 7\,J, because the contracts differ in duration.

\emph{Conclusion.} In a preregistered real-robot study at a fixed control
period, fixed-grid asynchronous execution lowered the compute-platform energy
of a typical pick-and-place attempt by 144\,J. In paired first-pass blocks,
a descriptive model assigns most of the saving to the removed wait. A saving in mean energy was not established: timeouts accounted for about half of all energy, and the interval of the timeout-rate difference includes the
break-even value of 3.9 percentage points. Energy comparisons of VLA execution should
count failed attempts and report the timeout rate and cost.

\section*{Acknowledgment}
Generative AI was used in this work: Codex (OpenAI) for the experiment, test
and analysis code; Claude (Anthropic) for drafting and editing the text of
all sections and for the figure scripts; ChatGPT (OpenAI) and Gemini (Google)
for reviewing drafts; and GPT-6.2 Sol (OpenAI) for the initial outcome labels
(Section~\ref{sec:labels}). The authors checked all code, analyses and text
and are responsible for the content.


\begin{thebibliography}{99}

\bibitem{pi0}
K.~Black \emph{et al.}, ``$\pi_0$: A vision-language-action flow model for
general robot control,'' in \emph{Proc. Robot.: Sci. Syst. (RSS)}, Los
Angeles, CA, USA, 2025.

\bibitem{pi05}
K.~Black \emph{et al.}, ``$\pi_{0.5}$: A vision-language-action model with
open-world generalization,'' in \emph{Proc. 9th Conf. Robot Learn. (CoRL)},
ser. Proc. Mach. Learn. Res., vol.~305, 2025, pp. 17--40.

\bibitem{smolvla}
M.~Shukor \emph{et al.}, ``SmolVLA: A vision-language-action model for
affordable and efficient robotics,'' arXiv:2506.01844, 2025.

\bibitem{rtc}
K.~Black, M.~Y. Galliker, and S.~Levine, ``Real-time execution of action
chunking flow policies,'' in \emph{Adv. Neural Inf. Process. Syst.
(NeurIPS)}, vol.~38, 2025.

\bibitem{vlash}
J.~Tang \emph{et al.}, ``VLASH: Real-time VLAs via future-state-aware
asynchronous inference,'' arXiv:2512.01031, 2025.

\bibitem{bid}
Y.~Liu, J.~I. Hamid, A.~Xie, Y.~Lee, M.~Du, and C.~Finn, ``Bidirectional
decoding: Improving action chunking via guided test-time sampling,'' in
\emph{Proc. Int. Conf. Learn. Represent. (ICLR)}, 2025.

\bibitem{jetsonpi}
Z.~Yang \emph{et al.}, ``EagleVLA: Towards onboard real-time robot control
via foresight-aligned asynchronous inference,'' arXiv:2607.12659, 2026.

\bibitem{vishwanathan}
M.~Vishwanathan, S.~Subramanian, and A.~Raghunathan, ``Characterizing VLA
models: Identifying the action generation bottleneck for edge AI
architectures,'' arXiv:2603.02271, 2026.

\bibitem{zhou}
K.~Zhou, Q.~Chen, D.~Peng, Z.~Li, X.~Li, and J.~Gu, ``Characterizing
vision-language-action models across XPUs: Constraints and acceleration for
on-robot deployment,'' in \emph{Proc. 43rd Int. Conf. Mach. Learn. (ICML)},
ser. Proc. Mach. Learn. Res., vol.~306, 2026, pp. 164773--164786.

\bibitem{jung}
S.~Jung, S.~Moon, J.~Jeong, J.~Lee, and J.~Huh, ``Beyond LLM serving:
Characterizing vision-language-action workloads for embodied AI system
design,'' in \emph{Proc. 32nd ACM Int. Conf. Archit. Support Program. Lang.
Oper. Syst. (ASPLOS)}, 2027, to be published. arXiv:2610.05062.

\bibitem{li}
Z.~Li, H.~Yang, Z.~Chen, Y.~Chen, Y.~Lin, and C.~Li, ``From inference
efficiency to embodied efficiency: Revisiting efficiency metrics for
vision-language-action models,'' arXiv:2603.19131, 2026.

\bibitem{acttune}
Q.~Zou, B.~Gao, W.~Zhao, W.-F. Wong, B.~He, and T.~Mitra, ``ActTune:
Action-aware precision and GPU operating-point adaptation for
energy-efficient vision-language-action inference,'' arXiv:2610.08444, 2026.

\bibitem{skipvla}
K.~Agrawal, M.~A. Rahman, R.~A. Yeh, and Z.~Kingston, ``SkipVLA: Skipping VLA
steps with classical planning for fast robot manipulation,''
arXiv:2609.20648, 2026.

\bibitem{ulap}
D.~Cao \emph{et al.}, ``VLA-ULAP: Interleaving cloud VLA calls with
ultra-lightweight local action prediction at the edge,'' arXiv:2609.18663,
2026.

\bibitem{thor}
S.~Maheshwari, S.~H. Sheshadri, L.~S. Karumbunathan, and A.~Pathak,
``Introducing NVIDIA Jetson Thor, the ultimate platform for physical AI,''
NVIDIA Developer Blog, Aug. 2025. [Online]. Available:
\url{https://developer.nvidia.com/blog/introducing-nvidia-jetson-thor-the-ultimate-platform-for-physical-ai/}

\bibitem{so101}
R.~Knight \emph{et al.}, ``Standard open SO-100 \& SO-101 arms,'' GitHub
repository. Accessed: Dec.~6, 2026. [Online]. Available:
\url{https://github.com/TheRobotStudio/SO-ARM100}

\bibitem{nosek}
B.~A. Nosek, C.~R. Ebersole, A.~C. DeHaven, and D.~T. Mellor, ``The
preregistration revolution,'' \emph{Proc. Natl. Acad. Sci. USA}, vol.~115,
no.~11, pp. 2600--2606, 2018.

\bibitem{flowmatching}
Y.~Lipman, R.~T.~Q. Chen, H.~Ben-Hamu, M.~Nickel, and M.~Le, ``Flow matching
for generative modeling,'' in \emph{Proc. Int. Conf. Learn. Represent.
(ICLR)}, 2023.

\bibitem{thorpower}
NVIDIA, ``Jetson Thor product family,'' in \emph{Jetson Linux Developer
Guide}, release 38.4, Platform Power and Performance. [Online]. Available:
\url{https://docs.nvidia.com/jetson/archives/r38.4/DeveloperGuide/SD/PlatformPowerAndPerformance/JetsonThor.html}

\bibitem{lerobot}
R.~Cadene \emph{et al.}, ``LeRobot: An open-source library for end-to-end
robot learning,'' arXiv:2602.22818, 2026.

\bibitem{hl}
J.~L. Hodges, Jr. and E.~L. Lehmann, ``Estimates of location based on rank
tests,'' \emph{Ann. Math. Statist.}, vol.~34, no.~2, pp. 598--611, 1963.

\bibitem{williams}
E.~J. Williams, ``Experimental designs balanced for the estimation of
residual effects of treatments,'' \emph{Aust. J. Sci. Res. A}, vol.~2, no.~2,
pp. 149--168, 1949.

\end{thebibliography}
\end{document}